\documentclass[10pt]{article}

\usepackage[T1]{fontenc}
\usepackage[utf8]{inputenc}
\usepackage{lmodern}
\usepackage{microtype}
\usepackage[a4paper,top=0.68in,bottom=0.70in,left=0.68in,right=0.68in]{geometry}
\usepackage{setspace}
\usepackage{amsmath,amssymb}
\usepackage{graphicx}
\usepackage{booktabs}
\usepackage{array}
\usepackage{tabularx}
\usepackage[table]{xcolor}
\usepackage[labelfont=bf,labelsep=period]{caption}
\usepackage{cite}
\usepackage{url}
\usepackage{dblfloatfix}
\usepackage[hidelinks]{hyperref}


\newcommand{\PageTopFigure}[1]{\begin{figure*}[!tbp]#1\end{figure*}}

\newcommand{\Qt}{\mathcal{Q}}
\newcommand{\Qti}{\mathcal{Q}^{-1}}
\newcommand{\xhc}{\mathbf{x}_{\mathrm{hc}}}
\newcommand{\zemb}{\mathbf{z}}

\begin{document}

\title{\bfseries Complementing morphometric learning with a frozen MRI foundation model for brain age estimation}
\author{
Abd Ur Rehman$^{1,\dagger}$, Muhammad Umar Farooq$^{2,\dagger}$, Azka Rehman$^{3}$, Junaid Qadir$^{4}$,\\[2pt] Auriel Willette$^{5}$, Jaber Abu Qahouq$^{6}$, Irbaz Bin Riaz$^{1}$, Eric Yang$^{8}$, \\ Muhammad Usman$^{7,8,*}$, Dong-Kyu Chae$^{2,*}$\\[4pt]
\footnotesize $^{1}$Division of Hematology and Oncology, Mayo Clinic, United States\\
\footnotesize $^{2}$Department of Computer Science, Hanyang University, Seoul, South Korea\\
\footnotesize $^{3}$Department of Biomedical Sciences, Seoul National University, Seoul, South Korea\\
\footnotesize $^{4}$Qatar University, Doha, Qatar\\
\footnotesize $^{5}$Department of Neurology, Rutgers University, New Brunswick, NJ, USA\\
\footnotesize $^{6}$Department of Electrical and Computer Engineering, The University of Alabama, Tuscaloosa, Alabama, USA\\
\footnotesize $^{7}$Department of Anesthesiology, Perioperative and Pain Medicine, Stanford University School of Medicine, Stanford, CA, USA\\
\footnotesize $^{8}$Department of Pathology, Stanford University School of Medicine, Stanford, CA, USA\\
\footnotesize $^{*}$Corresponding authors\\
\footnotesize $^{\dagger}$These authors contributed equally to this work
}
\date{}
\twocolumn[{
\begin{@twocolumnfalse}
\maketitle
\begin{minipage}{0.94\textwidth}
\begin{abstract}
\noindent
Brain age estimated from structural magnetic resonance imaging (sMRI) is a candidate biomarker of brain health in ageing and neurodegenerative disease. Morphometric models are anatomically interpretable, but their reliance on predefined regions limits their attainable accuracy, which has motivated more advanced deep learning approaches. Foundation models (FMs) represent the latest of these advances, yet how to utilize them effectively for brain age estimation remains largely unexplored. We propose a hybrid framework that averages the predictions of a multi-layer perceptron (MLP) trained on morphometric measurements and a ridge regression model fitted to embeddings from a frozen FM pretrained on sMRI (3D-Neuro-SimCLR). On held-out healthy participants of the multi-site OpenBHB dataset, the proposed framework achieved a mean absolute error of 2.816 years, significantly outperforming both the morphometric-only (3.054 years) and best single-FM (3.382 years) pipelines. In comparisons with four other FMs and ten alternative morphometric regressors, this pairing gave the lowest error: the MLP outperformed every other morphometric regressor, and 3D-Neuro-SimCLR improved it the most. The results highlight the potential of hybrid approaches in which frozen FMs complement interpretable morphometric models.
\end{abstract}
\end{minipage}
\vspace{8pt}
\end{@twocolumnfalse}
}]

\section*{Introduction}\label{sec:intro}

Ageing is the primary risk factor for most neurodegenerative diseases, such as
Alzheimer's disease and Parkinson's disease, and is accompanied by changes in
brain structure throughout life~\cite{hou2019ageing,fjell_aging} (Fig.~\ref{fig:concept}b).
Brain age depicts structural
brain changes as a single value, defined as the age predicted for an individual
by a model trained on structural magnetic resonance imaging (MRI) data from
healthy people~\cite{cole2017,smith2019brainagedelta}. The difference between
predicted brain age and chronological age, referred to as the brain age gap
(Fig.~\ref{fig:concept}a), has been associated with amyloid-$\beta$ pathology
and more advanced stages of Alzheimer's disease in individuals without
dementia~\cite{cumplido2023}, with faster disease progression in Parkinson's
disease~\cite{hahnel2025pdbrainage} and with worsening disability in multiple
sclerosis~\cite{larosa2025}. Image-derived biomarkers are likewise being used
opportunistically in other organs, for example to stratify cardiovascular risk
from routine abdominal CT~\cite{rehman2025opportunistic}, and mobile health
technologies are extending such assessments to resource-limited
settings~\cite{latif2018mobile}. Since the brain age gap
is measured relative to a model of healthy ageing, accurate age estimation in
healthy individuals that generalizes across imaging sites is a prerequisite for
its use as a biomarker~\cite{openbhb,dular2024,dularbase2024}, because scans
from different sites differ in scanner hardware, acquisition protocol and image
quality, including artefacts such as subject
motion~\cite{usman2020retrospective,latif2018automating} and the effects of
reconstruction from accelerated acquisitions~\cite{usman2025complex}.
The present study addresses this prerequisite in a large multi-site cohort of
healthy participants, as a basis for the later evaluation of brain age gaps in
clinical cohorts.

\PageTopFigure{%
  \centering
  \includegraphics[page=1,width=0.98\linewidth]{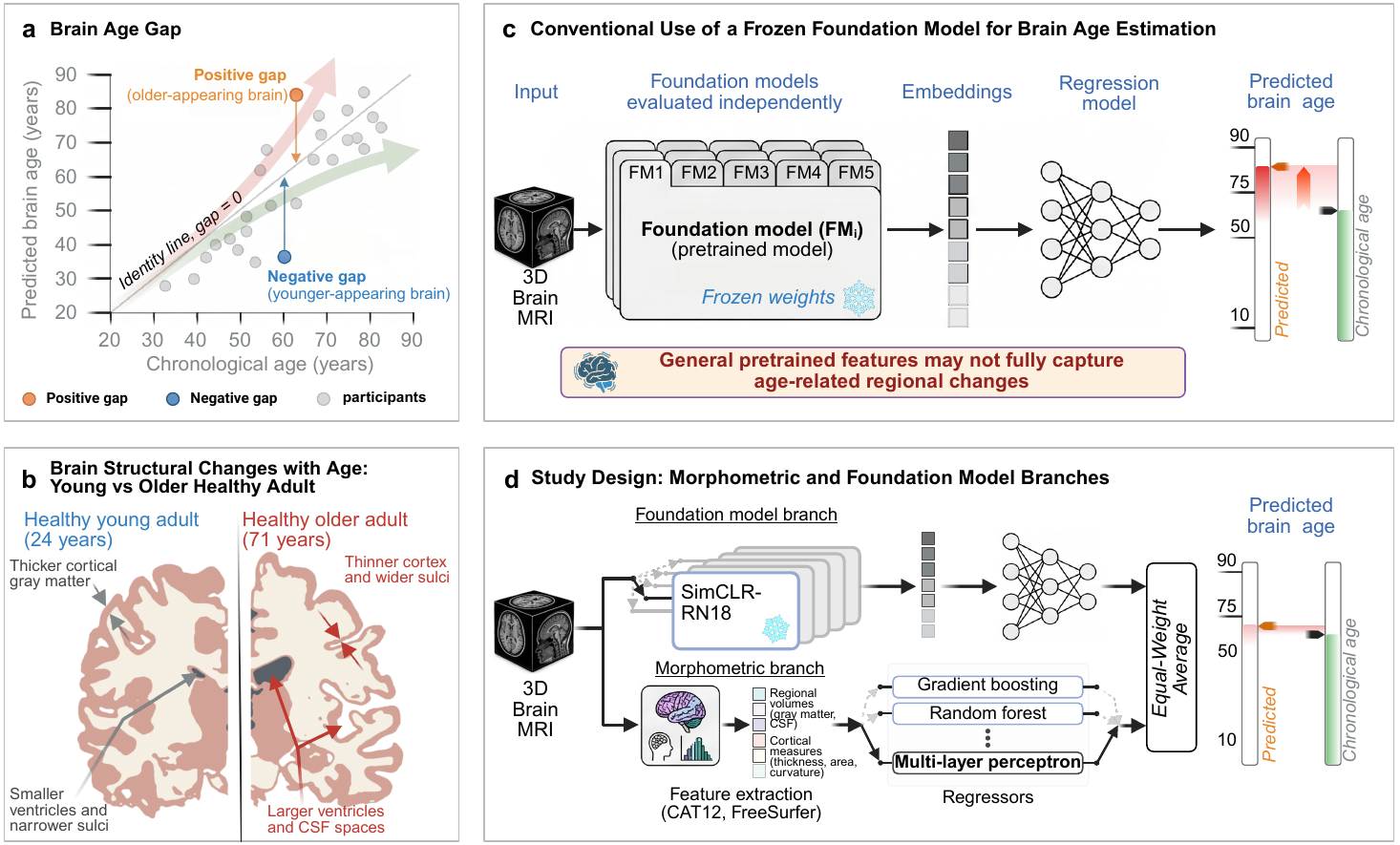}
  \caption{\textbf{Brain age estimation and the design of this study.}
  \textbf{a}, The brain age gap is the difference between the age predicted
  from the brain and chronological age; positive and negative gaps indicate
  brains that appear older or younger than expected.
  \textbf{b}, Brain structure in a healthy young adult (24 years) and a
  healthy older adult (71 years), drawn from the MRI of two example
  participants; the older brain has a thinner cortex, wider sulci and larger
  ventricles.
  \textbf{c}, Conventional use of a frozen foundation model: the pretrained
  model produces an embedding, from which a regression model estimates age.
  \textbf{d}, Design of this study: age is estimated from the embedding of a
  frozen foundation model (foundation model branch) and from morphometric
  features (morphometric branch) of the same scan, and the two estimates are
  combined by an equal-weight average. SimCLR-RN18 and the multi-layer
  perceptron are the proposed models. FM, foundation model.}
  \label{fig:concept}
}

Brain age has conventionally been estimated from morphometric features derived
from T1-weighted structural MRI. Tools such as CAT12 and FreeSurfer extract
regional gray-matter volumes and cortical measurements, including thickness and
surface area, from each scan~\cite{cat12,freesurfer}, and a regression model is
then trained to predict age from the extracted
features~\cite{more2023,cumplido2023,yu2024}. Each feature corresponds to an
anatomically defined region, which allows model predictions to be interpreted
in terms of regional anatomy~\cite{debonis2024}, an aim shared by hybrid CNNs
that integrate handcrafted gradient histograms for interpretable medical image
classification~\cite{alwajih2026phog}. Estimation accuracy depends on
both the feature representation and the learning algorithm~\cite{more2023}. In
previous studies~\cite{ahmed2023,debonis2024}, regression models and a deep
neural network trained on regional morphometric features achieved a mean
absolute error (MAE) of approximately 3.2 years, which is comparable to that of
a 3-D convolutional neural network (CNN) trained on images~\cite{debonis2024}.
Despite their interpretability and competitive accuracy, morphometry-based
models are restricted to predefined regions and measurements and cannot use
image information outside them. CNNs, which learn directly from brain MRI and
are widely used for tasks such as tumor and stroke lesion
segmentation~\cite{ullah2022cascade,rehman2023selective,usman2025stroke} and
image classification~\cite{ullah2020hybrid}, are not subject to the same
restriction when trained end to end for age
estimation~\cite{cole2017,sfcn,bashyam2020}. Comparable architectures are used
throughout medical imaging, for example for lung nodule segmentation and
detection~\cite{usman2020volumetric,usman2023deha,usman2024meds,usman2025multi}
and for mandibular canal and teeth segmentation~\cite{usman2022dual,kanwal2023mask}.
Subsequent image-based brain age
models have added deeply supervised multitask
autoencoding~\cite{kanwal2026deeply}, sex-aware adversarial variational
autoencoders~\cite{rehman2026} and multimodal neuroimaging
fusion~\cite{usman2026}; however, these models require task-specific supervised
training with age labels. Semi-supervised learning can reduce the number of
labels needed, as shown for breast and thyroid
ultrasound~\cite{farooq2023residual,farooq2026ssmt}, retinal
images~\cite{ullah2023ssmd} and chest radiographs~\cite{ullah2023mtss}, but it
still requires labelled data for the target task. Beyond medical imaging, other
researchers have applied deep learning to heart
sounds~\cite{latif2018phonocardiographic}, speech~\cite{latif2018cross} and
facial expressions~\cite{usman2017facial}, and advanced modelling and control
to power electronic
systems~\cite{rehman2024critical,rehman2024improved,rehman2023state}.

\PageTopFigure{%
  \centering
  \includegraphics[width=\linewidth]{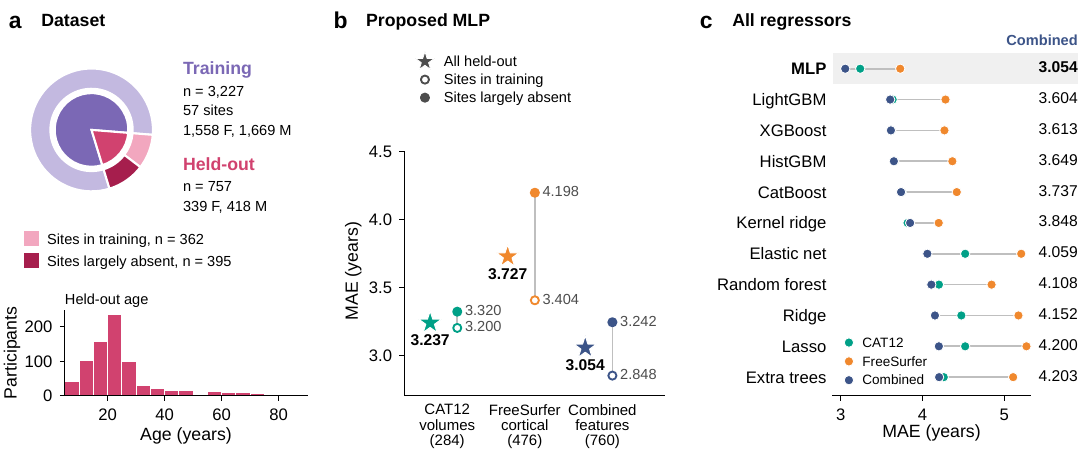}
  \caption{\textbf{Dataset and age estimation from morphometric features.}
  \textbf{a}, OpenBHB participants used in this study. The inner pie shows the
  training set and the held-out set; the outer ring divides the held-out set
  into participants from sites represented in training and from sites largely
  absent from it. The histogram shows the age distribution of the held-out
  participants. F, female; M, male.
  \textbf{b}, MAE of the proposed MLP trained on CAT12 regional volumes (284
  features), FreeSurfer cortical measurements (476 features) or both (760
  features). Stars show all 757 held-out participants; open and filled circles
  show the two site groups in \textbf{a}.
  \textbf{c}, MAE of the MLP and 10 other regressors on the same three feature
  sets, ordered by their MAE on the combined features, which is printed on the
  right.}
  \label{fig:morph}
}

Task-specific supervised models of this kind have been developed for many other
imaging problems, including COVID-19 screening and cardiomegaly detection on
chest radiographs~\cite{latif2020leveraging,ullah2023densely,lee2021evaluation},
knee osteoarthritis grading~\cite{farooq2023dc} and HER2 quantification in
pathology~\cite{usman2025her2}.
Foundation models pretrained by self-supervised learning on large unlabelled
datasets have recently emerged as a powerful alternative and provide meaningful
representations that transfer across a range of downstream
tasks~\cite{simclr3d,brainiac,brainsegfounder,swinbrain,triad,brainfound2026}.
Beyond neuroimaging, foundation models have been compared for opportunistic
cardiovascular risk prediction from chest radiographs~\cite{rehman2026chest}
and retinal images~\cite{lee2025optimizing}, and their features have been
fused with local image evidence for medical image
segmentation~\cite{khan2026legdino}. Self-supervised masked image modeling and
anatomy-guided representation learning have also improved robustness in
ultrasound segmentation~\cite{farooq2025mim,farooq2025anatomy}, and large
language models are being evaluated on clinical prescribing
tasks~\cite{phongpreecha2026large}.
Since pretrained weights are publicly available for several of these models,
they can be used as frozen feature extractors, with only a simple
regression model trained on the extracted embeddings
(Fig.~\ref{fig:concept}c). However, the suitability of frozen foundation models
for brain age estimation has not been fully established. Kaczmarek et al.\
found that the fine-tuned 3D-Neuro-SimCLR encoder achieved the lowest age
prediction error in an independent cohort, whereas linear probing of the frozen
encoder was less accurate than a supervised network trained from
scratch~\cite{simclr3d}. In a recent benchmark of four frozen foundation
models, two outperformed models based on FreeSurfer-derived cortical thickness
and surface area, whereas the remaining two did not perform consistently
better~\cite{encin2026}. It is therefore important to determine whether frozen
foundation models can match morphometric models that incorporate regional
volumes in addition to cortical measurements. Furthermore, the effect of
integrating foundation model embeddings with morphometric features derived from
the same scans has not been systematically evaluated.

To address these gaps, we developed a two-branch framework for brain age
estimation that integrates morphometric features with foundation model
embeddings derived from the same T1-weighted scans (Fig.~\ref{fig:concept}d).
Morphometric features comprise regional measurements defined a priori, whereas
foundation model embeddings are learned from the whole image without reference
to an anatomical parcellation. The two representations may therefore capture
complementary age-related information. Unlike existing approaches that
incorporate anatomical measures during encoder
pretraining~\cite{barbano2026anatcl}, the proposed framework requires no
additional pretraining, which keeps its computational cost low, an important
consideration for deployment on IoT and edge devices~\cite{iqbal2024ldmres}.
Combining complementary predictions or representations has also proven
effective elsewhere, for example through self-ensembles for thyroid nodule
segmentation~\cite{farooq2025gdssa} and multi-scale self-distillation in
IoMT-integrated sonography~\cite{usman2024intelligent}. In the morphometric branch, a multi-layer perceptron
(MLP) estimates brain age from 760 regional volumes and cortical measurements.
An MLP was chosen because age-related change is spread over many correlated
regional measurements whose relation to age is not linear across the lifespan,
and because non-linear models have performed well on such
features~\cite{more2023,debonis2024}. In the foundation model branch, ridge
regression estimates age from the embedding of the frozen 3D-Neuro-SimCLR
encoder (hereafter SimCLR-RN18), a 3-D ResNet-18 pretrained by contrastive
learning~\cite{simclr,simclr3d}. SimCLR-RN18 was selected because it was
pretrained exclusively on whole-brain T1-weighted images at 1~mm isotropic
resolution, using 44,958 scans from 18,759 individuals in 11 public datasets
covering healthy ageing and neurological disease, and because it provides a
compact whole-brain embedding with publicly available weights~\cite{simclr3d}.
The final brain age estimate is the average of the predictions of the two
branches. Combining complementary estimators in this way parallels long-standing
practice in control engineering, such as disturbance-observer-based and
iterative learning control of motor drives and
inverters~\cite{ryu2021comparative,ryu2026robust,basit2021robust} and optimal,
deadbeat and predictive control
strategies~\cite{rehman2021optimal,rehman2022computationally,nguyen2021improved}.

\PageTopFigure{%
  \centering
  \includegraphics[width=\linewidth]{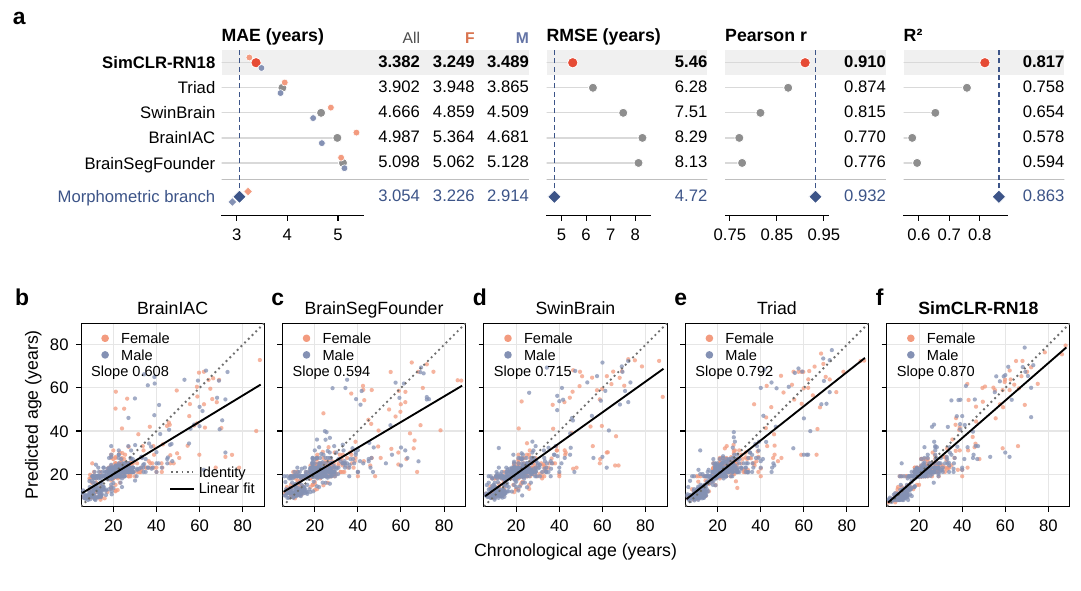}
  \caption{\textbf{Frozen foundation models as standalone predictors.}
  \textbf{a}, MAE, RMSE, Pearson correlation ($r$) and $R^2$ of the five frozen
  foundation models in the 757 held-out participants, ordered by MAE. For MAE,
  the values for all, female (F) and male (M) participants are given, and the
  small dots above and below each row mark the female and male values. The
  diamond and dashed line in each column mark the morphometric branch, shown
  for reference.
  \textbf{b}--\textbf{f}, Predicted versus chronological age for BrainIAC
  (\textbf{b}), BrainSegFounder (\textbf{c}), SwinBrain (\textbf{d}), Triad
  (\textbf{e}) and SimCLR-RN18 (\textbf{f}). Each point is one held-out
  participant, coloured by sex (339 female and 418 male). The dotted line is the
  identity and the solid line is the least-squares fit of predicted on
  chronological age, whose slope is given in each panel.}
  \label{fig:found}
}

We developed and evaluated the proposed framework on OpenBHB, a public multi-site
dataset of T1-weighted scans from healthy participants~\cite{openbhb}, using
3,227 participants for model development and 757 held-out participants for
testing. We benchmarked SimCLR-RN18 against four related foundation models with
publicly available pretrained weights, developed for brain or 3-D MRI (Triad,
SwinBrain, BrainIAC and
BrainSegFounder)~\cite{triad,swinbrain,brainiac,brainsegfounder}, and
benchmarked the MLP against linear, kernel, tree-ensemble and gradient-boosting
regressors trained on the same morphometric features. In ablation analyses, we
evaluated all 55 pairings of 11 morphometric regressors with the five
foundation models. We also assessed performance separately at imaging sites
represented in the training set and at sites largely absent from it, and in
female and male participants. To interpret the models, we examined the
relationship between the foundation model embeddings and age, mapped the image
regions to which the foundation model predictions were sensitive, and ranked
brain regions by their importance to the MLP. The morphometric MLP achieved an
MAE of 3.054 years and outperformed all five foundation models, of which
SimCLR-RN18 was the most accurate (MAE, 3.382 years). The proposed framework
reduced the MAE to 2.816 years, with an MAE of 2.632 years at sites represented
in the training set and 2.984 years at sites largely absent from it. The gain
arose because the two branches made partly different errors. Combining with
SimCLR-RN18 lowered the error of all 11 morphometric regressors, whereas
combining the MLP with each of the other four foundation models provided no
comparable benefit. The pallidum and putamen were the most important regions
for the MLP, with smaller contributions distributed across the cortex.

\section*{Results}\label{sec:results}

\subsection*{Brain age estimation from morphometric features}

All models were trained on 3,227 OpenBHB participants and evaluated on 757
held-out participants, who were not used for training (Fig.~\ref{fig:morph}a;
Methods). Unless stated otherwise, accuracy is reported as the MAE, the mean
absolute difference between predicted and chronological age, in the
held-out participants.

The morphometric branch of the proposed framework consists of an MLP trained on
two groups of features extracted from each T1-weighted scan. The first group
comprises 284 regional gray-matter and cerebrospinal-fluid volumes extracted
with CAT12. With these volumes alone, the MLP achieved an MAE of 3.237 years
(Fig.~\ref{fig:morph}b). The second group comprises 476 cortical measurements
extracted with FreeSurfer: seven measures of thickness, volume, surface area and
curvature for each of 68 cortical regions. The MLP was less accurate on these
measurements alone (MAE, 3.727 years). When both groups were combined into 760
features, the MAE fell to 3.054 years, which was 0.183 years lower than with the
regional volumes alone and 0.673 years lower than with the cortical measurements
alone. The cortical measurements were therefore the weaker group on their own,
but they added information to the regional volumes. This finding reflects the
different content of the two groups. The regional volumes cover the whole brain,
including deep gray matter and cerebrospinal-fluid spaces, whereas the cortical
measurements describe the cortex only but separate its thickness, surface area
and curvature, which a regional volume combines into a single
number~\cite{openbhb}. Across five repeated training runs, the mean MAE followed
the same order: $3.263\pm0.061$ years for the regional volumes, $3.818\pm0.121$
years for the cortical measurements and $3.094\pm0.030$ years for the combined
features (mean $\pm$ SD).

To examine whether these results depended on the regressor, we compared the MLP
with 10 other regressors (linear, kernel, tree-ensemble and gradient-boosting
models) trained on the same three feature sets (Fig.~\ref{fig:morph}c;
Supplementary Table~1). The MLP had the lowest MAE on every feature set. On the
combined features, the next most accurate model was LightGBM (3.604 years), and
the MAEs of the remaining regressors ranged from 3.613 to 4.203 years. The MLP
was therefore more accurate than every linear, kernel and tree-based model. This
advantage reflects two properties of the data. The participants span childhood
to old age, a range over which regional measurements do not change linearly with
age~\cite{fjell_aging}, and age-related change is spread over many correlated
measurements, which the MLP can combine non-linearly within a single model. The
regional volumes gave a lower MAE than the cortical measurements for all 11
regressors, and combining the two groups gave a lower MAE than either group
alone for 10 of them. For kernel ridge regression, the MAE on the combined
features was 0.031 years higher than on the regional volumes alone. The MLP
trained on the combined features is the morphometric branch used in the rest of
this study.

\PageTopFigure{%
  \centering
  \includegraphics[width=0.95\linewidth]{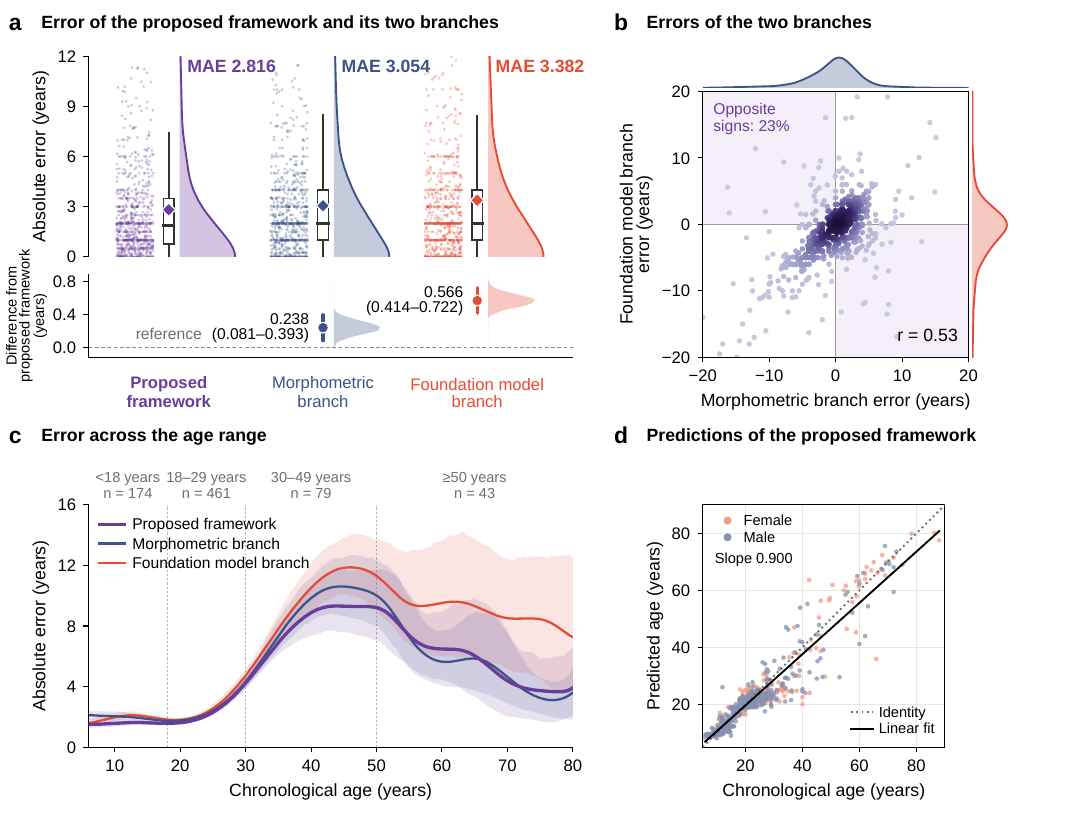}
  \caption{\textbf{Proposed two-branch framework.}
  \textbf{a}, Absolute error of each held-out participant ($N=757$) for the
  proposed framework and its two branches. Each distribution is shown as a density curve
  with the individual values beside it. Boxes give the median and interquartile
  range, whiskers extend to 1.5 times the interquartile range, and diamonds
  give the mean, which is the MAE. The axis is truncated at 12 years (3--5\% of
  participants lie above). Bottom, difference in MAE between each branch and
  the proposed framework, with its bootstrap distribution and 95\% confidence interval.
  \textbf{b}, Error of the foundation model branch against error of the
  morphometric branch. Each point is one participant, coloured by local point
  density, and the curves on the margins show the distribution of each error.
  Shaded quadrants contain participants for whom the two errors have opposite
  signs. Errors beyond $\pm20$ years (1.5\% of participants) are not shown.
  \textbf{c}, Mean absolute error as a function of chronological age for the
  proposed framework and its two branches (Gaussian kernel, bandwidth 4 years). Shaded
  bands are 95\% bootstrap intervals, and the labels above give the number of
  participants in each age group.
  \textbf{d}, Predicted versus chronological age for the proposed framework, coloured by
  sex. The dotted line is the identity and the solid line is the least-squares
  fit, whose slope is given.}
  \label{fig:framework}
}

\PageTopFigure{%
  \centering
  \includegraphics[width=\linewidth]{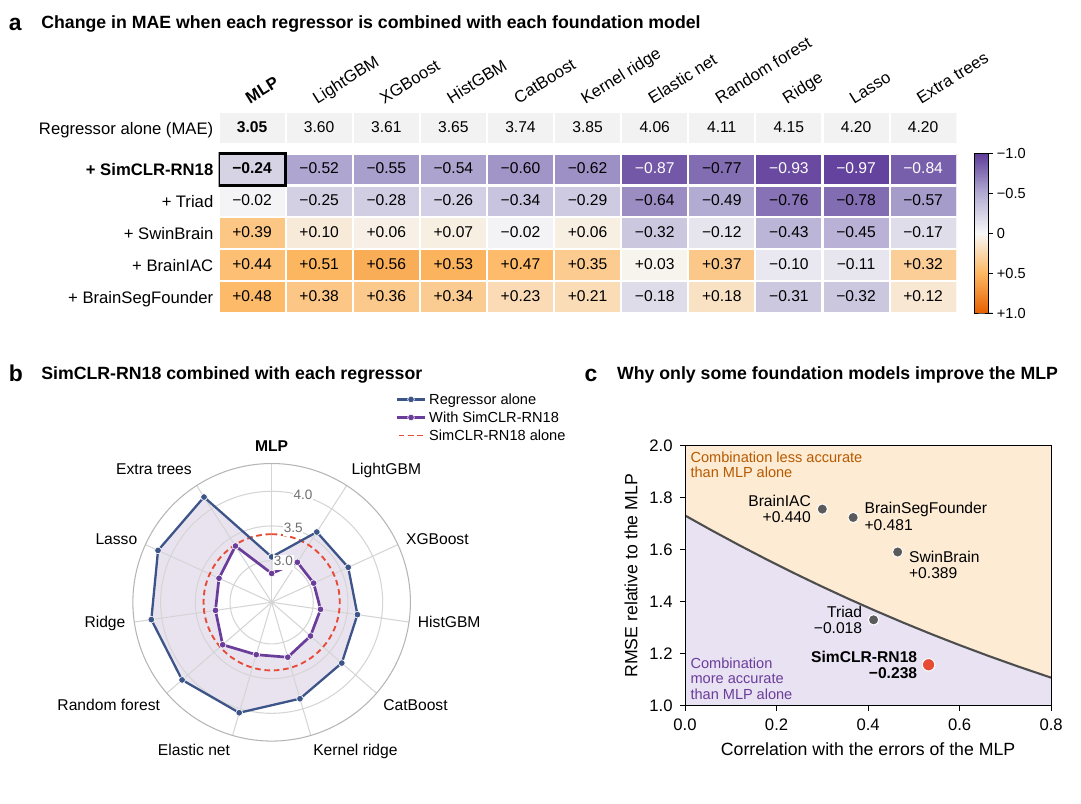}
  \caption{\textbf{Ablation of the regressor and the foundation model.}
  \textbf{a}, Change in MAE (years) when each of the 11 morphometric regressors
  is combined with each of the five foundation models, relative to the
  regressor alone. The top row gives the MAE of each regressor alone. Purple
  indicates a lower and orange a higher MAE after combination, and the outlined
  cell is the proposed framework.
  \textbf{b}, MAE of each regressor alone and combined with SimCLR-RN18. The
  dashed ring marks SimCLR-RN18 alone, and the rings are labelled in years;
  lower error is closer to the centre.
  \textbf{c}, Correlation between the errors of each foundation model and those
  of the MLP, against the RMSE of the foundation model relative to that of the
  MLP. The curve is the boundary $k^2+2ck=3$, below which the equal-weight
  average has a lower RMSE than the MLP alone. The value under each name is the
  change in the MAE of the MLP after combination.}
  \label{fig:ablation}
}

\subsection*{Frozen foundation models as standalone predictors}

The foundation model branch of the proposed framework uses SimCLR-RN18 as a
frozen feature extractor~\cite{simclr3d}. Each scan was passed through the
pretrained model without fine-tuning, the 400 coordinates of its 512-dimensional
embedding that correlated most strongly with age in the training set were
retained, and ridge regression was fitted to them (Methods). On the held-out
participants, this branch alone achieved an MAE of 3.382 years, with a root mean
squared error (RMSE) of 5.460 years, a Pearson correlation between predicted and
chronological age of $r=0.910$ and an $R^2$ of 0.817 (Fig.~\ref{fig:found}a,f).
Its MAE was 0.328 years higher than that of the morphometric branch (3.054
years). This difference is expected from the purpose of each branch. SimCLR-RN18
was pretrained without age labels to serve many tasks and was used here without
any additional training, whereas the MLP was trained directly for age on
measurements known to change with age~\cite{simclr3d}.

For comparison, we applied the same procedure to four other foundation models
for brain or 3-D MRI: Triad, SwinBrain, BrainIAC and
BrainSegFounder~\cite{triad,swinbrain,brainiac,brainsegfounder}. All four were
less accurate than SimCLR-RN18, with MAEs of 3.902, 4.666, 4.987 and 5.098
years, respectively (Fig.~\ref{fig:found}a--e). SimCLR-RN18 also had the lowest
RMSE and the highest $r$ and $R^2$ of the five models (Fig.~\ref{fig:found}a;
Supplementary Table~2). Its higher accuracy is consistent with its pretraining
on T1-weighted brain MRI, the type of image used in this study, and with its
compact whole-brain embedding~\cite{simclr3d}. None of the five matched the
morphometric branch: their MAEs were 0.328--2.044 years higher than that of the
MLP.

The predictions of all five models were compressed towards the middle of the age
range. The slope of predicted on chronological age was below one for every
model, from 0.870 for SimCLR-RN18 to 0.594 for BrainSegFounder, so that the age
of the youngest participants was overestimated and that of the oldest was
underestimated (Fig.~\ref{fig:found}b--f). Such compression is common in brain
age models, and it was most evident at older ages, which were less frequent in
the dataset than younger ages (Fig.~\ref{fig:morph}a).

\subsection*{Complementing morphometry with a foundation model branch}

In the proposed framework, the ages predicted by the morphometric branch and the
foundation model branch are averaged with equal weights (Methods). On the
held-out participants, the proposed framework achieved an MAE of 2.816 years,
with an RMSE of 4.457 years, $r=0.939$ and $R^2=0.878$
(Fig.~\ref{fig:framework}a; Supplementary Table~3). It was more accurate than
either branch alone on all four measures. The morphometric branch had an RMSE of
4.716 years, $r=0.932$ and $R^2=0.863$, and the foundation model branch had an
RMSE of 5.460 years, $r=0.910$ and $R^2=0.817$ (Fig.~\ref{fig:found}a).

The MAE of the proposed framework was 0.238 years (about 2.9 months) lower than that of the
morphometric branch (95\% confidence interval, 0.081--0.393 years) and 0.566
years lower than that of the foundation model branch (0.414--0.722 years),
corresponding to reductions of 7.8\% and 16.7\%, respectively (paired bootstrap
over participants; Fig.~\ref{fig:framework}a). The reduction relative to the
morphometric branch was also larger than the variation of that branch between
repeated training runs (SD, 0.030 years).

\PageTopFigure{%
  \centering
  \includegraphics[width=\linewidth]{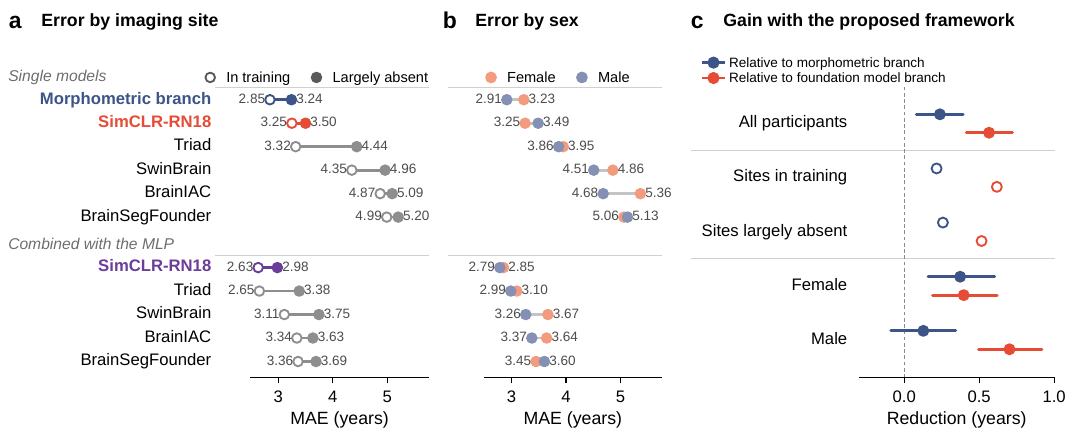}
  \caption{\textbf{Subgroup analysis by imaging site and sex.}
  \textbf{a}, MAE at sites represented in training (open circles) and at sites
  largely absent from it (filled circles), for each model alone and for each
  foundation model combined with the MLP.
  \textbf{b}, MAE in female and male participants for the same models.
  \textbf{c}, Reduction in MAE achieved by the proposed framework relative to the
  morphometric branch and to the foundation model branch, in all participants
  and in each subgroup. Lines are 95\% confidence intervals from a paired
  bootstrap over participants; open circles mark the site groups, for which no
  interval was computed.}
  \label{fig:subgroups}
}

The improvement arises because the two branches make partly different errors.
The morphometric branch uses regional measurements defined in advance, whereas
the foundation model branch uses an embedding of the whole image. The errors of
the two branches were only moderately correlated ($r=0.53$) and pointed in
opposite directions for 23\% of the participants (Fig.~\ref{fig:framework}b).
The errors were also of similar size (SD, 4.71 and 5.34 years), so averaging the
two predictions cancelled part of them.

The gain varied with age (Fig.~\ref{fig:framework}c). Below 18 years, the
morphometric branch overestimated age on average ($+1.43$ years) and the
foundation model branch underestimated it ($-0.50$ years), and the MAE fell from
2.13 years for the morphometric branch to 1.67 years for the proposed framework.
Between 18 and 30 years, where most participants lie, the MAE fell from 2.11 to
2.01 years, and between 30 and 50 years it fell from 9.09 to 8.25 years. In the
43 participants older than 50 years, the errors of the proposed framework and of
the morphometric branch were comparable (6.08 and 5.79 years).
When the participants were divided at 25 years, the proposed framework lowered the
MAE of the morphometric branch in both groups: by 0.253 years (95\% confidence
interval, 0.158--0.349 years) in the 537 younger participants (MAE, 1.52 years) and
by 0.201 years in the 220 older participants (MAE, 5.97 years), in whom the smaller
and more varied group gave a wider interval ($-0.276$ to 0.687 years).

The predictions of the proposed framework remained slightly compressed towards
the middle of the age range. The slope of predicted on chronological age was
0.900, which is the average of the slopes of the morphometric branch (0.929) and
the foundation model branch (0.870), as expected for the mean of two
predictions. The mean signed error was $-0.772$ years, meaning that age was
underestimated on average (Fig.~\ref{fig:framework}d). Accordingly, the
error was negatively correlated with age, to a similar degree for the proposed
framework ($r=-0.29$) and its two branches ($r=-0.19$ and $-0.31$). Such age-dependent bias
is common in brain age models and is usually corrected before brain age gaps are
interpreted~\cite{delange2020,smith2019brainagedelta}.

\PageTopFigure{%
  \centering
  \includegraphics[width=\linewidth]{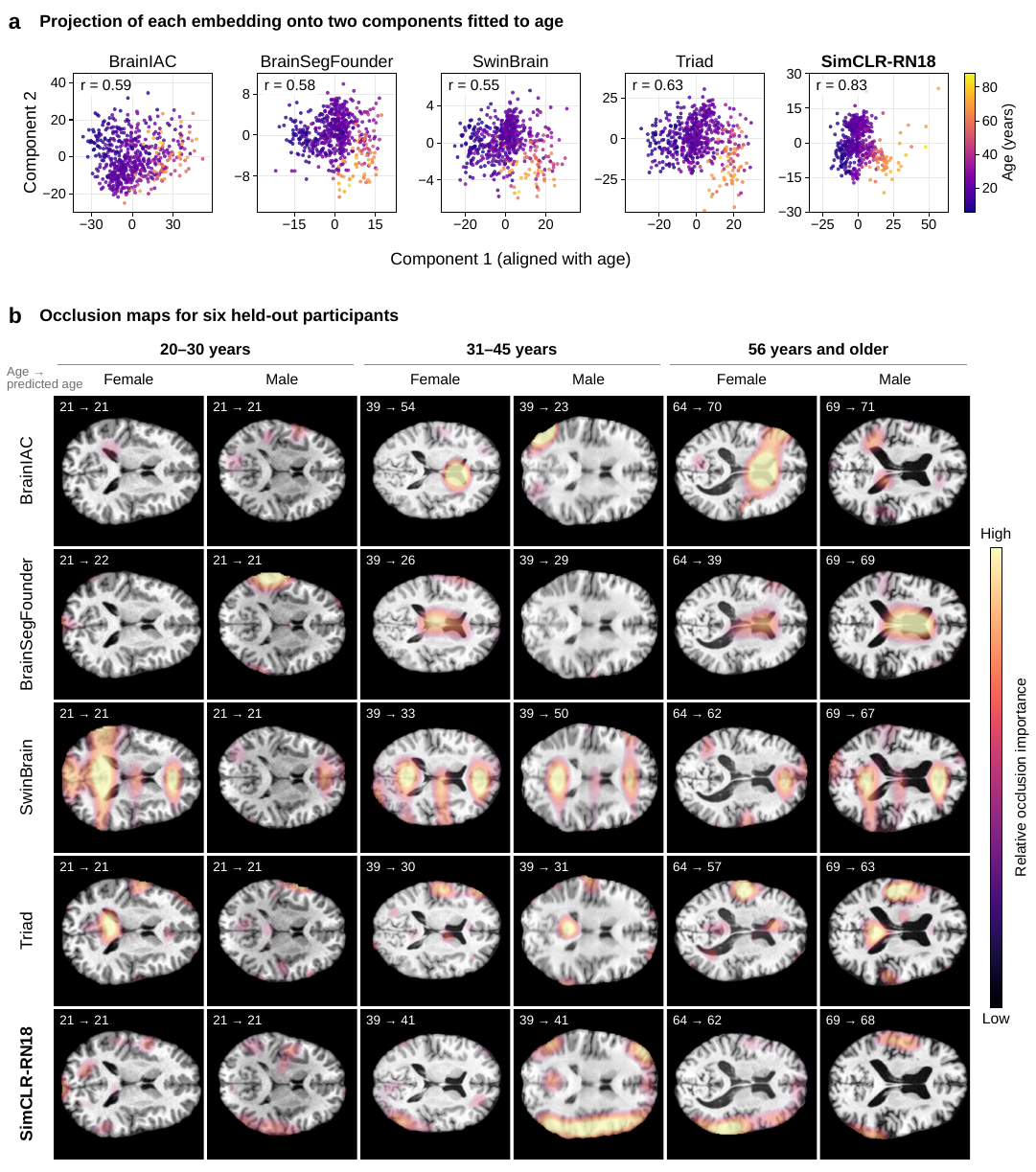}
  \caption{\textbf{Interpretation of the foundation model branch.}
  \textbf{a}, Projection of each embedding onto two partial least-squares
  components fitted to age, using all 3,984 participants. Points are coloured
  by age, and every seventh participant is shown ($n=570$). The value in each
  panel is the correlation between the first component and age. Axis ranges
  differ between panels.
  \textbf{b}, Occlusion maps for six held-out participants with accurate
  SimCLR-RN18 predictions, one female and one male in each of three age groups.
  Brighter colour marks regions where local blurring changed
  the prediction more. Each image is scaled separately. The label in each
  image gives the chronological age and the age predicted by that model.}
  \label{fig:interp}
}

\subsection*{Ablation of the regressor and the foundation model}

To test whether the gain depended on the particular pair of models, we replaced
each branch in turn. Each of the 11 morphometric regressors was combined with
each of the five foundation models by the same equal-weight average, giving 55
pairings (Fig.~\ref{fig:ablation}a; Supplementary Table~1).

With SimCLR-RN18 as the foundation model branch, the combination lowered the MAE
of all 11 regressors (Fig.~\ref{fig:ablation}a,b). The reduction ranged from
0.238 years for the MLP to 0.966 years for Lasso, and every combination
(2.816--3.365 years) was also more accurate than SimCLR-RN18 alone (3.382
years). The reduction was larger for the less accurate regressors, as expected
when a weaker predictor is averaged with a stronger one, and the MLP remained
the most accurate regressor after combination (2.816 years), followed by XGBoost
(3.065 years).

\PageTopFigure{%
  \centering
  \includegraphics[width=\linewidth]{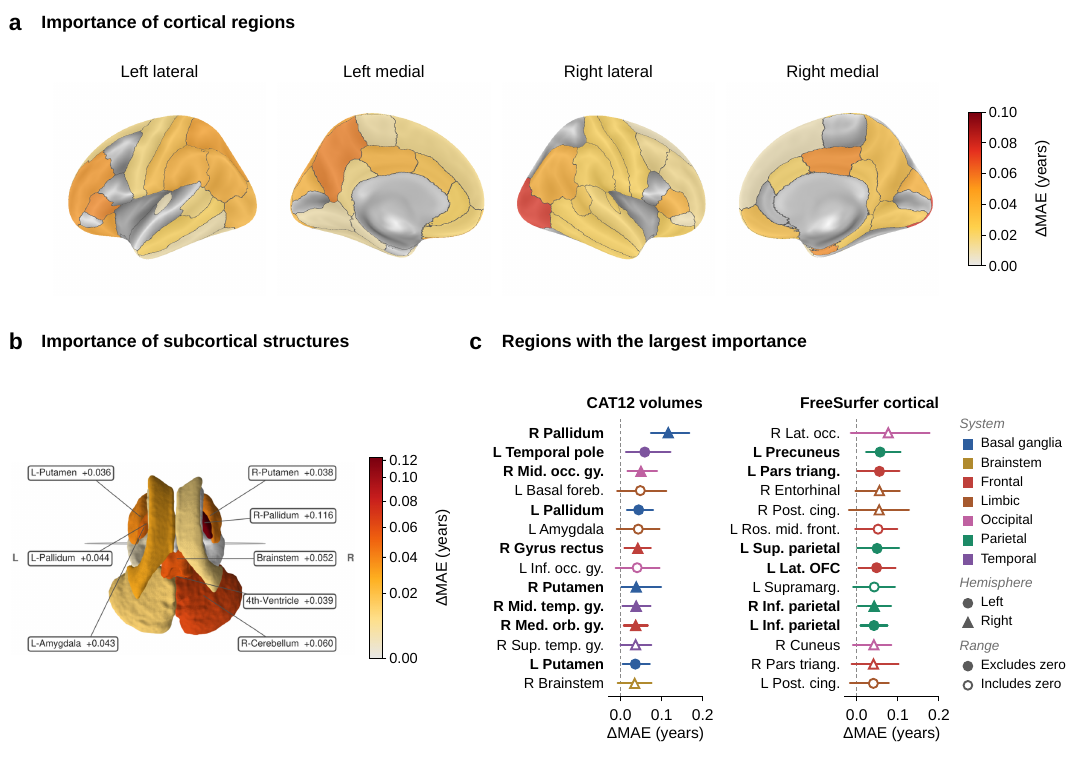}
  \caption{\textbf{Regional importance in the morphometric branch.}
  \textbf{a}, Increase in MAE when the features of each cortical region are
  permuted across participants, shown on the Desikan--Killiany surface.
  \textbf{b}, The same for subcortical structures, in a view from above; labels
  give the eight structures with the largest values.
  \textbf{c}, The 14 highest-ranked regions among the CAT12 volumes and among
  the FreeSurfer cortical measurements. Lines span the 2.5th--97.5th percentile
  range over 120 resamples of participants. Filled markers and bold names
  indicate ranges that exclude zero; colour indicates the anatomical system.}
  \label{fig:regions}
}

With the MLP as the morphometric branch, the choice of foundation model mattered
(Fig.~\ref{fig:ablation}a; Supplementary Fig.~1). SimCLR-RN18 lowered the MAE by
0.238 years, whereas Triad left it almost unchanged (3.036 versus 3.054 years),
and SwinBrain, BrainIAC and BrainSegFounder raised it to 3.443, 3.494 and 3.535
years, respectively. Across all regressors, Triad lowered the MAE of all 11,
whereas SwinBrain, BrainSegFounder and BrainIAC lowered the MAE of 6, 3 and 2,
all of which had an MAE above 3.7 years on their own.

Whether a foundation model improved the MLP followed from two properties of its
errors: their size relative to the errors of the MLP, and their correlation with
them (Fig.~\ref{fig:ablation}c). An equal-weight average of two models has a
lower RMSE than the better model only if $k^2+2ck<3$, where $k$ is the ratio of
the two RMSEs and $c$ is the correlation between the two sets of errors
(Methods). SimCLR-RN18 met this condition, with an RMSE 1.16 times that of the
MLP and an error correlation of 0.53. Triad lay close to the boundary (ratio,
1.33; correlation, 0.41), which matches its negligible effect on the MAE. The
errors of SwinBrain, BrainIAC and BrainSegFounder were no more correlated with
those of the MLP (0.30--0.47), but they were 1.59--1.76 times as large, which is
too large for averaging to help. The gain of the proposed framework therefore
requires a foundation model branch accurate enough to complement the
morphometric branch, and holds for every morphometric regressor examined.

\subsection*{Subgroup analysis by imaging site and sex}

We next examined whether the results held at imaging sites that were largely
absent from training, and in female and male participants. The held-out set
contains 362 participants from sites represented in training and 395 from sites
largely absent from it (Fig.~\ref{fig:morph}a).

Every model was less accurate at the sites largely absent from training
(Fig.~\ref{fig:subgroups}a), as expected when scanners and acquisition protocols
differ from those seen in training~\cite{openbhb,dular2024,dularbase2024}. The
MAE of the morphometric branch rose from 2.848 to 3.242 years, and that of
SimCLR-RN18 from 3.25 to 3.50 years. Of the two most accurate foundation models,
SimCLR-RN18 was far less affected than Triad, which was close to SimCLR-RN18 at
sites represented in training (3.32 years) but rose to 4.44 years at the other
sites. Among the morphometric features, the cortical measurements were more
sensitive to site than the regional volumes (Fig.~\ref{fig:morph}b).

The proposed framework was the most accurate model in both site groups
(Fig.~\ref{fig:subgroups}a,c). Its MAE was 2.632 years at sites represented in
training and 2.984 years at the other sites, which was 0.216 and 0.258 years
lower than that of the morphometric branch. The gain from combining was
therefore of similar size whether or not the sites had been seen in training.
The site groups also explain why SimCLR-RN18 was a better complement than Triad.
Combined with the MLP, the two were similar at sites represented in training
(2.632 and 2.654 years), but at the other sites the combination with Triad
(3.385 years) was less accurate than the MLP alone. A foundation model that
keeps its accuracy across sites is therefore needed for the combination to help
at new sites. The difference in MAE between the two site groups was 0.352 years
for the proposed framework, compared with 0.394 years for the morphometric
branch.

The proposed framework also had the lowest MAE in both sexes
(Fig.~\ref{fig:subgroups}b). In female participants, its MAE was 2.852 years,
compared with 3.226 years for the morphometric branch and 3.249 years for the
foundation model branch. In male participants, the values were 2.786, 2.914 and
3.489 years. The reduction relative to the morphometric branch was 0.373 years
in female participants (95\% confidence interval, 0.159--0.603 years) and 0.127
years in male participants ($-0.089$ to 0.344 years; Fig.~\ref{fig:subgroups}c).
This pattern follows from the criterion described above. In female participants
the two branches were equally accurate, which is the most favourable case for
averaging, whereas in male participants the morphometric branch was clearly the
more accurate of the two. The reduction did not differ significantly between the
sexes (difference, 0.246 years; 95\% confidence interval, $-0.061$ to 0.551
years). Among the foundation models, SimCLR-RN18 had the lowest MAE in both
sexes (Fig.~\ref{fig:found}a).

\subsection*{Model interpretation}

To understand what each branch relies on, we examined the embeddings of the
foundation models and the regional features of the morphometric branch.

We first projected each embedding onto two partial least-squares components
fitted to age (Fig.~\ref{fig:interp}a). The leading component of SimCLR-RN18 had
the strongest correlation with age ($r=0.83$), compared with 0.55--0.63 for the
other four models. Age is therefore closer to a single direction in the
SimCLR-RN18 embedding, which is consistent with its higher accuracy when age is
read out by a linear model. The order of the other models did not follow their
accuracy exactly: SwinBrain had the lowest correlation (0.55) but a lower MAE
than BrainIAC and BrainSegFounder, because the ridge model uses many coordinates
and not one direction.

We then mapped the image regions to which each prediction was sensitive, by
blurring one region at a time and recording the change in the output
(Fig.~\ref{fig:interp}b). In all five models, the sensitive regions were spread
across the brain and were not confined to one structure. This is consistent with
age-related change being distributed over the brain~\cite{fjell_aging}, and with
the benefit of an embedding that summarizes the whole image. Each map is scaled
within its image and therefore shows the location of the sensitive regions.

For the morphometric branch, we permuted the features of each of 209 regions
across participants and recorded the increase in MAE (Fig.~\ref{fig:regions}).
The right pallidum was the most important region: permuting its features raised
the MAE by 0.116 years (2.5th--97.5th percentile range, 0.074--0.167 years). The
left pallidum (0.044 years) and both putamina (0.036 and 0.038 years) also had
ranges that excluded zero (Fig.~\ref{fig:regions}b,c). Cortical regions
contributed less individually, and their importance was spread over parietal,
frontal and occipital regions (Fig.~\ref{fig:regions}a,c). Among them, the
ranges excluded zero for the left precuneus, left pars triangularis, left
superior parietal, left lateral orbitofrontal and both inferior parietal regions
(0.042--0.057 years). The morphometric branch therefore relied most on deep
gray-matter volumes, which the cortical measurements do not cover, and drew
smaller contributions from many cortical regions. This agrees with the higher
accuracy of the regional volumes and with the added value of the cortical
measurements reported above. These values describe the dependence of the trained
model on each region, and each range is reported for its region separately.

\section*{Discussion}\label{sec:discussion}

This study examined whether a frozen MRI foundation model can complement
morphometric learning for brain age estimation across imaging sites. An MLP
trained on 760 morphometric measurements was more accurate than each of five
frozen foundation models combined with ridge regression. Averaging the
prediction of the MLP with the prediction of SimCLR-RN18 lowered the MAE from
3.054 to 2.816 years, and SimCLR-RN18 improved all 11 morphometric regressors
examined. Among the other four foundation models, Triad left the error of the
MLP almost unchanged and the remaining three increased the error. Foundation
model embeddings were therefore a complement to morphometry and not a
substitute, and the largest gain was obtained with SimCLR-RN18, the most
accurate of the five foundation models.

The high accuracy of the morphometric branch is explained by the nature of its
input features. Regional volumes and cortical measurements are established
markers of ageing~\cite{fjell_aging} and are extracted by dedicated
pipelines~\cite{cat12,freesurfer}; the morphometric branch therefore operates
on features directly related to age. The two feature groups are also
complementary. The regional volumes cover the whole brain, including deep gray
matter and cerebrospinal-fluid spaces, whereas the cortical measurements
describe the thickness, surface area and curvature of the cortex separately.
This complementarity explains the higher accuracy of the combined features
compared with either group alone. The regional importance analysis is
consistent with this explanation: the morphometric branch relied most on the
pallidum and putamen, structures described only by the regional volumes, with
smaller contributions from many cortical regions. In addition, the MLP models
non-linear relations among many correlated measurements, a property suited to a
cohort spanning childhood to old age, and thus outperformed the 10 other
regressors on every feature set.

SimCLR-RN18 was selected for the foundation model branch on the basis of its
pretraining on T1-weighted brain MRI, and the comparison with four other
foundation models supported this choice. SimCLR-RN18 had the lowest error, the
strongest relation between its embedding and age and, unlike Triad, the second
most accurate model, retained most of its accuracy at sites largely absent from
training. These properties are consistent with contrastive pretraining on
T1-weighted brain scans from many datasets, which favours representations
stable across views of the same anatomy~\cite{simclr,simclr3d}. Foundation
models are pretrained without age labels to serve many tasks, whereas
morphometric features are established markers of ageing. The relevant question
is therefore the amount of age-related information a frozen embedding
contributes beyond morphometry, and not whether the embedding alone surpasses
morphometry. The strong relation between the first component of the SimCLR-RN18
embedding and age indicates that this information is largely accessible to a
linear model.

The gain from combining the two branches arises from the difference in the
information used by each branch. The morphometric branch relies on predefined
regional summaries, whereas the foundation model branch relies on the whole
image. The errors of the two branches were therefore only partly shared: the
correlation between the two sets of errors was 0.53, and the two errors had
opposite signs in 23\% of the participants. Averaging two predictions reduces
the component of the error not common to both, which lowers the overall error
when the two predictions are similarly accurate. This principle also accounts
for the outcomes obtained with the other foundation models. Averaging improves
on the more accurate of two models only when the error of the less accurate
model is of comparable size and is not strongly correlated with the error of
the more accurate model. SimCLR-RN18 satisfied both requirements, with an RMSE
1.16 times the RMSE of the MLP. Triad lay at the boundary (1.33 times), and the
RMSEs of SwinBrain, BrainIAC and BrainSegFounder were 1.6 to 1.8 times the RMSE
of the MLP, too large for averaging to be beneficial. The two requirements provide
a practical criterion for selecting a foundation model as a complement to an
existing model, since both quantities can be computed from the standalone
predictions before any combined model is built. The gain was not specific to
the MLP. SimCLR-RN18 lowered the error of all 11 morphometric regressors, which
demonstrates the robustness of the foundation model branch to the choice of
morphometric regressor, while the MLP provided the lowest error both before and
after combination.

The subgroup analyses demonstrate the consistency of the proposed framework
across imaging sites and sexes. OpenBHB aggregates ten public datasets acquired
at more than 60 sites in Europe, North America and Asia~\cite{openbhb}, and the
held-out set includes sites absent from training. The reduction in error
relative to the morphometric branch was similar at sites represented in
training (0.216 years) and at sites largely absent from training (0.258 years),
which indicates that the complementarity of the two branches is independent of
whether an acquisition site was seen during training. The site analysis also
identifies robustness across sites as a key requirement for the foundation
model. Triad matched SimCLR-RN18 at sites represented in training, but the
error of Triad increased markedly at the remaining sites, where the combination
of Triad with the MLP provided no gain over the MLP alone. The proposed
framework achieved the lowest error in both female and male participants. The
reduction relative to the morphometric branch was larger in female
participants, in whom the two branches were equally accurate, than in male
participants, in whom the morphometric branch was the more accurate of the two.
Across the age range, the
proposed framework lowered the error up to 50 years of age. Below 18 years, the
two branches erred in opposite directions on average, which produced the
largest relative gain. Above 50 years, where only 43 held-out participants were
available, the errors of the proposed framework and of the morphometric branch
were comparable.

Supplementary Table~4 lists the MAE reported by published brain age studies based on
structural MRI, with the cohort and the evaluation design of each study. Published
studies on OpenBHB have reported MAEs of 2.906--3.25
years~\cite{ahmed2023,debonis2024,usman2026,rehman2026}, and the MAE of the proposed
framework (2.816 years) compares favourably with these values. In
addition, the present result was obtained on a held-out set containing
acquisition sites absent from training, a more demanding evaluation than the
cross-validation used in several of these studies~\cite{openbhb}.
Cohorts and age ranges differ between studies and need to be considered when values
from other datasets are compared.

Some aspects of this study define its scope and the next steps. The cohort consisted
of healthy participants, most of them children and young adults, which is the
population on which brain age models are built; evaluation in older and clinical
cohorts is the next step towards clinical use of the brain age gap. The predictions
retain the age-dependent bias common to brain age models, for which standard
corrections are available~\cite{delange2020}.

In conclusion, this study evaluated frozen brain MRI foundation models for
brain age estimation and demonstrated that a frozen foundation model
complements morphometric learning. Among five foundation models, SimCLR-RN18
provided the most accurate age estimates and retained its accuracy across
imaging sites. Combined with a morphometric MLP, the most accurate single
model, SimCLR-RN18 reduced the MAE to 2.816 years without any additional
training of the foundation model, and the proposed framework achieved the
lowest error in both site groups and in both sexes. The criterion derived here,
based on the size and the correlation of the errors of two models, offers a
simple means of selecting foundation models as complements to morphometry. The
proposed framework therefore provides a practical basis for brain age
estimation and for the evaluation of brain age gaps in clinical cohorts.

\section*{Methods}

\PageTopFigure{%
  \centering
  \includegraphics[width=\linewidth]{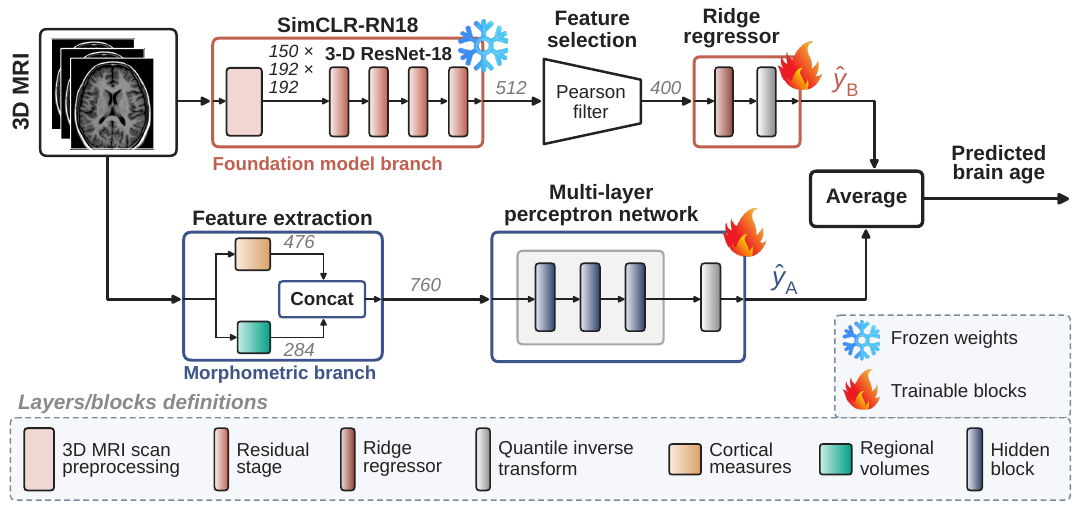}
  \caption{\textbf{Architecture of the proposed two-branch framework.}
  The foundation model branch (red) passes the preprocessed 3-D T1-weighted
  image through the frozen 3-D ResNet-18 of SimCLR-RN18, retains up to 400
  embedding coordinates selected by their correlation with age in the training
  set, and estimates age with ridge regression. The morphometric branch (navy)
  concatenates 476 cortical measures and 284 regional volumes and maps the
  resulting 760 features to age with a trainable MLP. The outputs of the two
  branches, $\hat{y}_{\mathrm{B}}$ and $\hat{y}_{\mathrm{A}}$, are returned to
  years and averaged with equal weights. Italic numbers give the image size and
  the number of features. Snowflakes denote frozen weights and flames denote
  trainable blocks.}
  \label{fig:overview}
}

\subsection*{Dataset}

All experiments used OpenBHB, a multi-site collection of T1-weighted brain MRI
from healthy participants that aggregates ten public datasets and provides each
scan as a minimally preprocessed image, as voxel-based morphometry and as
surface-based morphometry~\cite{openbhb}. The training set contained 3,227
participants from 57 acquisition sites (1,558 female and 1,669 male; age
$25.2\pm14.6$ years, range 6.0--86.2 years). All model fitting, hyperparameter selection and early stopping
used the training set only. The public OpenBHB validation set contained 757
participants (339 female and 418 male) and served only as the held-out set on
which all results are reported (Fig.~\ref{fig:morph}a).
OpenBHB includes only participants recruited as healthy controls by the
contributing studies, and its images passed a quality check~\cite{openbhb}. Among the
held-out participants, 27 were older than 60 years, 18 older than 65 years and 4
older than 75 years.

The held-out set comprises two groups of sites. The first contains 362
participants from sites that are represented in training (171 female and 191
male; age $24.6\pm13.5$ years, range 6.0--88.0 years). The second contains 395
participants (168 female and 227 male; age $23.0\pm12.0$ years, range 5.9--86.3
years), of whom 339 came from five sites absent from training and 56 from one
site that is represented in training; we refer to it as the group of sites
largely absent from training. Every model was evaluated on the same held-out
participants, which allows paired comparisons.

This secondary analysis used only publicly available, de-identified data. The
contributing studies obtained informed consent and local ethics approval, as
described in the OpenBHB data descriptor~\cite{openbhb}.

\subsection*{Overview of the proposed framework}

Each T1-weighted scan is represented in two ways (Fig.~\ref{fig:overview}). The
morphometric branch takes 760 regional volumes and cortical measurements and
maps them to age with an MLP. The foundation model branch passes the image
through SimCLR-RN18 with its weights frozen, selects the embedding coordinates
most correlated with age in the training set and fits a ridge regression. Each
branch returns a prediction in years, and the final estimate is their
equal-weight average.

The design follows from the different information in the two representations.
The morphometric features are explicit measures of tissue volume and cortical
geometry in predefined regions, whereas the embedding describes the whole image
and is learned without age labels. The average has no fitted parameters, so any
difference between the proposed framework and the morphometric branch reflects
the
foundation model branch and not additional fitting. The MLP and SimCLR-RN18
were chosen on the design grounds given below, before the comparison models
were evaluated; the comparison models were then trained and evaluated under the
same protocol.

\subsection*{Morphometric branch}

The morphometric branch used two groups of regional features provided with
OpenBHB~\cite{openbhb}. The first group comprised 284 volumes derived by
voxel-based morphometry with CAT12~\cite{cat12}: the gray-matter and
cerebrospinal-fluid volumes of the 142 regions of the Neuromorphometrics atlas.
The second group comprised 476 cortical measurements derived with
FreeSurfer~\cite{freesurfer}: seven measures for each of the 68 regions of the
Desikan--Killiany atlas, namely the mean and standard deviation of cortical
thickness, gray-matter volume, surface area, integrated mean curvature,
integrated Gaussian curvature and the intrinsic curvature index. Writing
$\mathbf{x}_{\mathrm{vol}}\in\mathbb{R}^{284}$ and
$\mathbf{x}_{\mathrm{cort}}\in\mathbb{R}^{476}$, the MLP used
\begin{equation}
\xhc =
\left[\,\mathbf{x}_{\mathrm{vol}}\,\|\,\mathbf{x}_{\mathrm{cort}}\,\right]
\in\mathbb{R}^{760}.
\label{eq:morph_concat}
\end{equation}
Features were standardized using means and standard deviations estimated in the
training set. The age distribution was bounded and right-skewed; both
branches were therefore trained on a transformed age, $\widetilde{y}=\Qt(y)$, obtained
with a quantile transformation to a Gaussian distribution (at most 1,000
quantiles) fitted in the training set. Predictions were returned to years with
the inverse transformation, $\Qti(\cdot)$.

An MLP suits dense, continuous morphometric measurements. Ageing is expressed
through many correlated regional measures whose relation to age need not be
linear, and feed-forward networks can represent such multivariate non-linear
mappings~\cite{hornik1989} while combining evidence across all regions. Dropout
and decoupled weight decay regularize this
flexibility~\cite{srivastava2014dropout,loshchilov2019adamw}. These properties,
together with the performance of non-linear models on morphometric features in
earlier brain age studies~\cite{ahmed2023,debonis2024}, motivated the MLP as
the morphometric branch.

The network contained three hidden blocks. The first mapped the 760 inputs to
width 389, and the next two kept width 389; every block comprised a linear
layer, a rectified linear unit and dropout with probability $p=0.1$. A final
linear layer produced a scalar on the transformed-age scale:
\begin{equation}
\hat{\mu}=\mathbf{w}^{\!\top}\phi(\xhc)+b,
\qquad
\mathbf{w}\in\mathbb{R}^{389}.
\label{eq:mlp_head_npj}
\end{equation}
The network therefore had the form
$760\rightarrow389\rightarrow389\rightarrow389\rightarrow1$, with 599,839
trainable parameters, and its prediction in years was
$\hat{y}_{\mathrm{A}}=\Qti(\hat{\mu})$. Training minimized the mean Huber loss
on the transformed age. For the residual $u_i=\hat{\mu}_i-\Qt(y_i)$ and
transition $\delta=1$,
\begin{equation}
\mathcal{L}_{\mathrm{A}}
=\frac{1}{N}\sum_{i=1}^{N}
\begin{cases}
\tfrac{1}{2}u_i^2, & |u_i|\leq\delta,\\
\delta\left(|u_i|-\tfrac{1}{2}\delta\right), & |u_i|>\delta ,
\end{cases}
\label{eq:huber_npj}
\end{equation}
which is quadratic for small residuals and linear for large
ones~\cite{huber1964}. This loss keeps precise gradients for typical errors
while limiting the influence of large residuals at the sparsely sampled ends of
the age range. Optimization used AdamW~\cite{loshchilov2019adamw} with a
learning rate of $10^{-3}$, weight decay of 0.01, batch size of 64 and
gradient-norm clipping at 1.0, with a cosine learning-rate schedule after a
10-epoch linear warm-up. Training ran for at most 200 epochs, with early
stopping on the MAE of a development split drawn from the training set
(patience, 20 epochs). The
number of epochs selected in this way was then used to refit the MLP on the
complete training set. The held-out set played no part in early stopping or in
any other training decision. The reported model used a random seed of 42. To
assess the variation between training runs, the MLP was retrained five times with
different random seeds on each feature set, and the mean and SD of the held-out MAE are
reported.

\subsection*{Foundation model branch}

SimCLR-RN18 (3D-Neuro-SimCLR) was chosen as the foundation model for four
reasons. First, it was pretrained on T1-weighted structural MRI, the type of
image in OpenBHB, using 44,958 scans from 18,759 participants in 11 public
datasets that span healthy populations and neurological conditions including
Alzheimer's disease, Parkinson's disease and stroke~\cite{simclr3d}. Second, it
extends the SimCLR contrastive objective to 3-D MRI: two augmented views of the
same scan are encouraged to have similar representations, and representations
of different scans are pushed apart~\cite{simclr,simclr3d}. Its 3-D ResNet-18
captures local and global anatomical structure, and global average pooling
gives a compact 512-dimensional representation of the whole brain. Third, its
source study reported transfer to age prediction and disease classification: a
fine-tuned model reached an MAE of $4.35\pm0.22$ years in the IXI cohort,
compared with $4.85\pm0.13$ years for a supervised ResNet-18, and an area under
the curve of $0.929\pm0.028$ for Alzheimer's disease classification in the AIBL
cohort~\cite{simclr3d}. Fourth, its released code and weights allow
reproducible use as a frozen feature extractor.

All results are reported on the OpenBHB held-out set, whose images and age labels
were not used to train, select or tune any model in this study. SimCLR-RN18 was
pretrained by its developers by self-supervision, without age labels, and its weights
were kept frozen here, so that no age information from any participant entered the
foundation model. Its pretraining data include the CoRR and GSP datasets, which are
also among the sources of OpenBHB~\cite{simclr3d,openbhb}.

Images were prepared with N4 bias-field correction~\cite{n4}, SynthStrip brain
extraction~\cite{synthstrip}, rigid registration to the MNI152-2009c template
with ANTs~\cite{ants}, SynthSeg parcellation~\cite{synthseg} and WhiteStripe
intensity normalization~\cite{whitestripe}, and were centre-cropped to
$150\times192\times192$ voxels, following the released preprocessing of the
model~\cite{simclr3d}.
The projection head of the model was removed, all weights remained frozen, and
the global-average-pooled output was kept as the embedding
$\zemb\in\mathbb{R}^{512}$. Embeddings were computed once, and all learning for
age took place in the regression that follows.

Let $\mathbf{z}_{\cdot,j}$ be the $j$th embedding coordinate across the
training participants. We retained $K_e=\min(400,d_z)$ coordinates with the
largest absolute Pearson correlation with chronological age,
\begin{equation}
\begin{aligned}
S = \operatorname*{arg\,max}_{S'}\quad&
\sum_{j\in S'}\left|
\operatorname{corr}(\mathbf{z}_{\cdot,j},\mathbf{y})\right|,\\[-2pt]
\text{subject to}\quad&
S'\subseteq\{1,\ldots,d_z\},\qquad |S'|=K_e .
\end{aligned}
\label{eq:topk_npj}
\end{equation}
Selection and standardization were fitted in the training set only. The
retained coordinates were passed to ridge regression~\cite{hoerl1970ridge}, with the regularization
strength selected by cross-validation in the training set from 30
logarithmically spaced values between $10^{-3}$ and $10^{5}$. The limit of 400
coordinates was fixed in advance as a compromise between keeping distributed
information and limiting the capacity of a linear model. The regression was
trained on the transformed age, and its output was returned to years to give
the prediction of the foundation model branch, $\hat{y}_{\mathrm{B}}$.

\subsection*{Fusion of morphometric and foundation model predictions}

The two predictions were combined after both had been returned to years:
\begin{equation}
\hat{y}
=\frac{1}{2}\left(\hat{y}_{\mathrm{A}}+\hat{y}_{\mathrm{B}}\right).
\label{eq:fusion_npj}
\end{equation}
The equal-weight average introduces no fitted coefficients. The same rule was
applied to every pairing of a morphometric regressor with a foundation model,
so that the pairings are directly comparable.

To examine why a foundation model did or did not improve the MLP, we used the
following condition. For two models with errors $e_1$ and $e_2$ and mean
squared errors $m_1$ and $m_2$, the mean squared error of their equal-weight
average is $(m_1+m_2+2c\sqrt{m_1m_2})/4$, where
$c=\overline{e_1e_2}/\sqrt{m_1m_2}$ is the correlation between the two sets of
errors. With $k=\sqrt{m_2/m_1}$, this is smaller than $m_1$ when $k^2+2ck<3$.

\subsection*{Comparison models and ablation analyses}

Four other foundation models for brain or 3-D MRI were evaluated in the same
way as SimCLR-RN18, each with the latest weights released at the time of
analysis. Triad combines masked modelling and text alignment on a large 3-D MRI
corpus~\cite{triad}. SwinBrain uses a Swin-UNETR trained on multi-contrast
clinical brain MRI~\cite{swinbrain,swinunetr}. BrainSegFounder uses a 3-D
Swin-UNETR pretrained on multimodal UK Biobank MRI~\cite{brainsegfounder}.
BrainIAC uses contrastive pretraining of a ViT-B/16 across multi-sequence
MRI~\cite{brainiac}. Each model was used with its own released input
handling, so that the comparison reflects the models as distributed, and the
same selection of up to 400 coordinates, transformed age and ridge regression
were applied to all five embeddings.

The MLP was compared with 10 other regressors: ridge regression, lasso, elastic
net, kernel ridge regression, random forest, extremely randomized trees,
histogram-based gradient boosting, LightGBM, XGBoost and CatBoost. Each was trained on the regional volumes, on the cortical measurements
and on their combination. For the ablation analysis, the prediction of each of
the 11 regressors on the combined features was averaged with that of each of
the five foundation models using Eq.~\ref{eq:fusion_npj}, which gave 55
pairings (Supplementary Table~1).

\subsection*{Evaluation metrics and statistical analysis}

MAE in years was the primary measure of accuracy, in line with recommendations
for brain age studies~\cite{dularbase2024,delange2022metrics}. For participant
$i=1,\ldots,N$, let $y_i$ and $\hat{y}_i$ denote chronological and predicted
age, $e_i=\hat{y}_i-y_i$, $a_i=|e_i|$, $\bar{y}=N^{-1}\sum_i y_i$ and
$\bar{\hat{y}}=N^{-1}\sum_i\hat{y}_i$. The measures were
\begin{equation}
\begin{aligned}
\mathrm{MAE}
&=\frac{1}{N}\sum_{i=1}^{N}a_i,
&
\mathrm{ME}
&=\frac{1}{N}\sum_{i=1}^{N}e_i,\\
\mathrm{RMSE}
&=\sqrt{\frac{1}{N}\sum_{i=1}^{N}e_i^2},
&
R^2
&=1-\frac{\sum_{i=1}^{N}e_i^2}
{\sum_{i=1}^{N}(y_i-\bar{y})^2}.
\end{aligned}
\label{eq:metrics_error}
\end{equation}
where ME is the mean signed error. The $R^2$ compares the squared error with
that of predicting the mean age and is distinct from $r^2$. The Pearson
correlation was
\begin{equation}
r=
\frac{\sum_{i=1}^{N}(y_i-\bar{y})(\hat{y}_i-\bar{\hat{y}})}
{\sqrt{\sum_{i=1}^{N}(y_i-\bar{y})^2}
 \sqrt{\sum_{i=1}^{N}(\hat{y}_i-\bar{\hat{y}})^2}}.
\label{eq:pearson_npj}
\end{equation}
The spread of the absolute and signed errors between participants was
summarized by
\begin{equation}
\begin{aligned}
\mathrm{SD}_{|e|}
&=\sqrt{\frac{\sum_i(a_i-\mathrm{MAE})^2}{N-1}},\\
\mathrm{SD}_{e}
&=\sqrt{\frac{\sum_i(e_i-\mathrm{ME})^2}{N-1}}.
\end{aligned}
\label{eq:error_sd_npj}
\end{equation}
and the compression of predictions towards the middle of the age range by the
regression of predicted on chronological age,
\begin{equation}
\hat{y}_i=\alpha+\beta y_i+\varepsilon_i ,
\label{eq:age_bias_npj}
\end{equation}
for which $\alpha=0$ and $\beta=1$ indicate predictions that follow the
identity.

For the two main comparisons, between the proposed framework and each of its
branches,
the reduction in MAE was
\begin{equation}
d_i=
\left|\hat{y}^{\,\mathrm{base}}_i-y_i\right|
-\left|\hat{y}^{\,\mathrm{fused}}_i-y_i\right|,
\qquad
\Delta=\frac{1}{N}\sum_{i=1}^{N}d_i .
\label{eq:fusion_delta_npj}
\end{equation}
Confidence intervals were obtained with a paired bootstrap over participants,
which drew indices $I_1^{(b)},\ldots,I_N^{(b)}$ with replacement and calculated
\begin{equation}
\begin{aligned}
\Delta^{*(b)}
&=\frac{1}{N}\sum_{j=1}^{N}d_{I_j^{(b)}},\\
\mathrm{CI}^{\mathrm{pct}}_{0.95}
&=\Bigl[
Q_{0.025}\!\left(\{\Delta^{*(b)}\}_{b=1}^{B}\right),\\[-2pt]
&\hspace{1.5em}
Q_{0.975}\!\left(\{\Delta^{*(b)}\}_{b=1}^{B}\right)
\Bigr],\qquad B=10{,}000 .
\end{aligned}
\label{eq:bootstrap_npj}
\end{equation}
with the percentile method~\cite{efron1993bootstrap}. The intervals describe
the uncertainty arising from the sampling of participants. The same bootstrap was
applied within female and within male participants, and within participants
younger than 25 years and aged 25 years or older. For the two site groups,
MAE values are reported without intervals.

The errors of the two branches were compared with the Pearson correlation
between their signed errors and with the proportion of participants whose two
errors had opposite signs. The MAE was also computed in four age groups (below
18, 18--29, 30--49, and 50 years or older) and as a function of age, using a
Gaussian kernel with a bandwidth of 4 years and 95\% intervals from 400
bootstrap resamples. For the foundation models (Supplementary Table~2), the
sampling variability of the RMSE was summarized by its bootstrap standard error
over 5,000 resamples,
\begin{equation}
\begin{aligned}
\widehat{\mathrm{SE}}_{\mathrm{boot}}(\mathrm{RMSE})
&=\left[
\frac{1}{B-1}\right.\\[-2pt]
&\quad\left.\times\sum_{b=1}^{B}
\left(\mathrm{RMSE}^{*(b)}
-\overline{\mathrm{RMSE}^{*}}\right)^2
\right]^{1/2},\\[-2pt]
&\hspace{6em} B=5{,}000.
\end{aligned}
\label{eq:rmse_bootse_npj}
\end{equation}
Brain age error depends on age range, sample composition and prediction
variance~\cite{delange2022metrics}; the cohort and the evaluation design of each
published study are therefore listed with its MAE (Supplementary Table~4).

\subsection*{Model interpretation}

For the projection of the embeddings (Fig.~\ref{fig:interp}a), each embedding
was standardized and projected onto two partial least-squares components fitted
to age, using all 3,984 training and held-out participants. The first component
was oriented to correlate positively with age. Every seventh participant was
plotted ($n=570$), and the reported correlation used all participants.

The occlusion maps (Fig.~\ref{fig:interp}b) show the brain regions on which
each model relies. Six held-out participants were used, one female and one male
in each of three age groups (20--30, 31--45, and 56 years or older). Within
each group, the participant with the most accurate SimCLR-RN18 prediction was
taken, so that the maps describe the regions used when the prediction of the
foundation model branch is correct. Local regions of the image were blurred in
turn, and the absolute change in the output of the ridge regression on the
transformed-age scale was recorded. The same axial level, chosen to maximize
the summed importance for SimCLR-RN18, is shown for all models, and each image
is scaled separately.

Regional importance in the morphometric branch (Fig.~\ref{fig:regions}) was
assessed by jointly permuting all features of each of 209 regions (141 CAT12
regions and 68 cortical regions) across the 757 held-out participants. This keeps the relations among
the features of a region and breaks their relation to age. Importance was the
resulting increase in held-out MAE. The 2.5th--97.5th percentile ranges were
obtained from 120 resamples of participants, and each range is reported for its
region separately. The values describe how much the trained model depends on
each region.

\section*{Data availability}
The OpenBHB dataset used here is available from its original
distributors~\cite{openbhb}.

\section*{Code availability}
The analysis code for the morphometric branch, the foundation model branch,
their combination and the figures will be released in a public repository.

\section*{Author contributions}
Abd Ur Rehman: Writing--original draft, Visualization, Software, Methodology.
Muhammad Umar Farooq: Writing--review and editing, Visualization, Validation,
Software, Investigation.
Azka Rehman: Writing--original draft, Validation, Software, Methodology.
Auriel Willette: Writing--review, editing, and design evaluation.
Jaber Abu Qahouq: Writing--review, editing, and design evaluation.
Irbaz Bin Riaz: Writing--review, editing, and design evaluation.
Junaid Qadir: Writing--review and editing, Investigation, Supervision.
Eric Yang: Writing--review and editing, Investigation, Supervision.
Muhammad Usman: Writing--review and editing, Supervision, Conceptualization.
Dong-Kyu Chae: Writing--review and editing, Supervision, Methodology,
Investigation.

\section*{Competing interests}
The authors declare no financial or non-financial competing interests.

\bibliographystyle{unsrt}
\bibliography{references}

\clearpage
\onecolumn
\setcounter{table}{0}
\setcounter{figure}{0}
\renewcommand{\tablename}{Supplementary Table}
\renewcommand{\figurename}{Supplementary Fig.}
\renewcommand{\theHtable}{S\arabic{table}}
\renewcommand{\theHfigure}{S\arabic{figure}}
\begin{center}
{\Large\bfseries Supplementary Information}
\end{center}
\vspace{6pt}

\begin{table}[h!]
\centering
\caption{MAE (years) of the 11 morphometric regressors in the 757 held-out
participants. The first three columns give each regressor alone, trained on the
CAT12 regional volumes, on the FreeSurfer cortical measurements or on both. The
last five columns give the regressor trained on the combined features after its
prediction is averaged with that of each foundation model. Regressors are ordered
by their MAE on the combined features.}
\label{tab:s1}
\small
\setlength{\tabcolsep}{5pt}
\begin{tabular}{@{}l ccc ccccc@{}}
\toprule
 & \multicolumn{3}{c}{Regressor alone} & \multicolumn{5}{c}{Combined features, averaged with} \\
\cmidrule(lr){2-4}\cmidrule(l){5-9}
Regressor & \shortstack{CAT12\\volumes} & \shortstack{FreeSurfer\\cortical} & Combined &
\shortstack{SimCLR-\\RN18} & Triad & \shortstack{Swin-\\Brain} & \shortstack{Brain-\\IAC} & \shortstack{BrainSeg-\\Founder} \\
\midrule
Foundation model alone & -- & -- & -- & 3.382 & 3.902 & 4.666 & 4.987 & 5.098 \\
\midrule
\textbf{MLP (proposed)} & 3.237 & 3.727 & 3.054 & 2.816 & 3.036 & 3.443 & 3.494 & 3.535 \\
LightGBM & 3.634 & 4.281 & 3.604 & 3.086 & 3.351 & 3.707 & 4.116 & 3.980 \\
XGBoost & 3.617 & 4.268 & 3.613 & 3.065 & 3.336 & 3.670 & 4.168 & 3.974 \\
HistGBM & 3.655 & 4.365 & 3.649 & 3.112 & 3.387 & 3.715 & 4.180 & 3.992 \\
CatBoost & 3.745 & 4.419 & 3.737 & 3.141 & 3.397 & 3.713 & 4.207 & 3.962 \\
Kernel ridge & 3.817 & 4.198 & 3.848 & 3.225 & 3.558 & 3.913 & 4.194 & 4.059 \\
Elastic net & 4.522 & 5.208 & 4.059 & 3.187 & 3.420 & 3.739 & 4.093 & 3.881 \\
Random forest & 4.201 & 4.845 & 4.108 & 3.334 & 3.614 & 3.989 & 4.479 & 4.286 \\
Ridge & 4.475 & 5.174 & 4.152 & 3.218 & 3.397 & 3.722 & 4.055 & 3.845 \\
Lasso & 4.522 & 5.272 & 4.200 & 3.234 & 3.425 & 3.747 & 4.087 & 3.880 \\
Extra trees & 4.260 & 5.109 & 4.203 & 3.365 & 3.637 & 4.038 & 4.525 & 4.322 \\
\bottomrule
\end{tabular}
\end{table}

\begin{table}[h!]
\centering
\caption{Accuracy of the five frozen foundation models alone, in all held-out
participants ($N=757$), at sites represented in training ($N=362$) and at sites
largely absent from training ($N=395$). MAE is given with the SD of the absolute
errors between participants, and RMSE with its bootstrap standard error (5,000
resamples); these describe spread and sampling variability and are not
confidence intervals. On the same participants, the morphometric branch had an
MAE of 3.054 years.}
\label{tab:s2}
\small
\setlength{\tabcolsep}{7pt}
\begin{tabular}{@{}l l c c c c@{}}
\toprule
Foundation model & Participants & MAE $\pm$ SD (years) & RMSE $\pm$ SE (years) & Pearson $r$ & $R^2$ \\
\midrule
\textbf{SimCLR-RN18} & All held-out & $3.38 \pm 4.29$ & $5.46 \pm 0.32$ & $0.910$ & $0.817$ \\
 & Sites in training & $3.25 \pm 4.41$ & $5.47 \pm 0.49$ & $0.918$ & $0.836$ \\
 & Sites largely absent & $3.50 \pm 4.18$ & $5.45 \pm 0.40$ & $0.904$ & $0.792$ \\
\addlinespace
Triad & All held-out & $3.90 \pm 4.92$ & $6.28 \pm 0.34$ & $0.874$ & $0.758$ \\
 & Sites in training & $3.32 \pm 4.46$ & $5.55 \pm 0.49$ & $0.917$ & $0.832$ \\
 & Sites largely absent & $4.44 \pm 5.26$ & $6.87 \pm 0.47$ & $0.834$ & $0.669$ \\
\addlinespace
SwinBrain & All held-out & $4.67 \pm 5.88$ & $7.51 \pm 0.43$ & $0.815$ & $0.654$ \\
 & Sites in training & $4.35 \pm 6.14$ & $7.51 \pm 0.67$ & $0.839$ & $0.692$ \\
 & Sites largely absent & $4.96 \pm 5.64$ & $7.50 \pm 0.55$ & $0.788$ & $0.606$ \\
\addlinespace
BrainIAC & All held-out & $4.99 \pm 6.62$ & $8.29 \pm 0.52$ & $0.770$ & $0.578$ \\
 & Sites in training & $4.87 \pm 6.30$ & $7.96 \pm 0.66$ & $0.813$ & $0.654$ \\
 & Sites largely absent & $5.09 \pm 6.90$ & $8.57 \pm 0.78$ & $0.714$ & $0.486$ \\
\addlinespace
BrainSegFounder & All held-out & $5.10 \pm 6.34$ & $8.13 \pm 0.43$ & $0.776$ & $0.594$ \\
 & Sites in training & $4.99 \pm 6.57$ & $8.24 \pm 0.63$ & $0.796$ & $0.629$ \\
 & Sites largely absent & $5.20 \pm 6.13$ & $8.03 \pm 0.59$ & $0.750$ & $0.549$ \\
\bottomrule
\end{tabular}
\end{table}

\clearpage

\begin{table}[h!]
\centering
\caption{Accuracy of each foundation model combined with the MLP by an
equal-weight average. MAE is given with the SD of the absolute errors and the
mean signed error (ME) with the SD of the signed errors between participants.
Slope and intercept are those of the least-squares fit of predicted on
chronological age (ideal values, 1 and 0).}
\label{tab:s3}
\small
\setlength{\tabcolsep}{4.5pt}
\begin{tabular}{@{}l c c c c c c c@{}}
\toprule
Model & \shortstack{MAE $\pm$ SD\\(years)} & \shortstack{ME $\pm$ SD\\(years)} & \shortstack{RMSE\\(years)} & $R^2$ & $r$ & Slope & \shortstack{Intercept\\(years)} \\
\midrule
\multicolumn{8}{@{}l}{\itshape All held-out participants ($N=757$)} \\[1pt]
\textbf{SimCLR-RN18 + MLP (proposed)} & $2.816 \pm 3.457$ & ${-}0.772 \pm 4.392$ & $4.457$ & $0.878$ & $0.939$ & $0.900$ & $1.610$ \\
Triad + MLP & $3.036 \pm 3.508$ & ${-}0.661 \pm 4.593$ & $4.637$ & $0.868$ & $0.933$ & $0.860$ & $2.658$ \\
SwinBrain + MLP & $3.443 \pm 4.005$ & ${-}0.695 \pm 5.237$ & $5.279$ & $0.829$ & $0.912$ & $0.822$ & $3.540$ \\
BrainIAC + MLP & $3.494 \pm 4.049$ & ${-}0.940 \pm 5.266$ & $5.346$ & $0.824$ & $0.914$ & $0.769$ & $4.562$ \\
BrainSegFounder + MLP & $3.535 \pm 4.083$ & ${-}0.758 \pm 5.348$ & $5.398$ & $0.821$ & $0.911$ & $0.762$ & $4.905$ \\
\addlinespace
\multicolumn{8}{@{}l}{\itshape Sites in training ($N=362$)} \\[1pt]
\textbf{SimCLR-RN18 + MLP (proposed)} & $2.632 \pm 3.119$ & ${-}0.241 \pm 4.076$ & $4.078$ & $0.909$ & $0.954$ & $0.928$ & $1.533$ \\
Triad + MLP & $2.654 \pm 2.962$ & ${-}0.137 \pm 3.977$ & $3.974$ & $0.914$ & $0.956$ & $0.939$ & $1.357$ \\
SwinBrain + MLP & $3.112 \pm 3.898$ & ${-}0.311 \pm 4.981$ & $4.984$ & $0.864$ & $0.930$ & $0.872$ & $2.842$ \\
BrainIAC + MLP & $3.341 \pm 3.876$ & ${-}0.606 \pm 5.084$ & $5.113$ & $0.857$ & $0.928$ & $0.816$ & $3.916$ \\
BrainSegFounder + MLP & $3.363 \pm 3.980$ & ${-}0.520 \pm 5.188$ & $5.206$ & $0.852$ & $0.926$ & $0.799$ & $4.429$ \\
\addlinespace
\multicolumn{8}{@{}l}{\itshape Sites largely absent from training ($N=395$)} \\[1pt]
\textbf{SimCLR-RN18 + MLP (proposed)} & $2.984 \pm 3.736$ & ${-}1.259 \pm 4.615$ & $4.778$ & $0.840$ & $0.923$ & $0.861$ & $1.947$ \\
Triad + MLP & $3.385 \pm 3.914$ & ${-}1.141 \pm 5.050$ & $5.171$ & $0.813$ & $0.910$ & $0.762$ & $4.351$ \\
SwinBrain + MLP & $3.746 \pm 4.082$ & ${-}1.047 \pm 5.444$ & $5.537$ & $0.786$ & $0.892$ & $0.758$ & $4.524$ \\
BrainIAC + MLP & $3.635 \pm 4.201$ & ${-}1.245 \pm 5.417$ & $5.551$ & $0.784$ & $0.899$ & $0.708$ & $5.486$ \\
BrainSegFounder + MLP & $3.693 \pm 4.173$ & ${-}0.977 \pm 5.489$ & $5.568$ & $0.783$ & $0.894$ & $0.714$ & $5.605$ \\
\bottomrule
\end{tabular}
\end{table}

\begin{table}[h!]
\centering
\caption{Published brain age studies based on structural MRI, with the cohort and the
evaluation design of each study. MAE is in years. For M-AVAE and SA-AVAE, the result for
structural MRI alone is listed.}
\label{tab:s4}
\scriptsize
\setlength{\tabcolsep}{4pt}
\renewcommand{\arraystretch}{1.08}
\begin{tabularx}{\textwidth}{@{}>{\raggedright\arraybackslash}p{2.35cm}
>{\raggedright\arraybackslash}p{3.75cm}
X
>{\centering\arraybackslash}p{1.25cm}@{}}
\toprule
Study & Method / architecture & Cohort and evaluation & MAE \\
\midrule
Cole et al.\ (2017)~\cite{cole2017} & 3-D CNN on grey-matter maps &
Multi-cohort, $n=2{,}001$; independent evaluation & 4.16 \\
Bashyam et al.\ (2020)~\cite{bashyam2020} & DeepBrainNet, 2-D CNN &
Multi-site, $n=14{,}468$; independent evaluation & 4.12 \\
Dartora et al.\ (2024)~\cite{dartora2024} & 3-D CNN with minimal preprocessing &
Six cohorts, 17{,}296 MRIs; held-out estimate & 2.99 \\
Ren et al.\ (2022)~\cite{ren2022} & Transfer-learned 3-D CNN, sMRI &
Recruited cohort, $n=93$; independent evaluation & 4.91 \\
Ahmed et al.\ (2023)~\cite{ahmed2023} & Regional features and regression &
OpenBHB; cross-validation & 3.25 \\
Dular et al.\ (2024)~\cite{dularbase2024} & BASE multi-site 3-D CNN &
Multi-site benchmark; independent evaluation & $3.25\pm2.70$ \\
De Bonis et al.\ (2024)~\cite{debonis2024} & DenseNet-121 / morphometric DNN &
OpenBHB; leave-one-site-out development and independent evaluation & 3.08--3.21 \\
Kim et al.\ (2025)~\cite{kim2025} & 3-D DenseNet-169 with bias correction &
Multi-source research MRI; held-out evaluation & 3.68 \\
BrainIAC (2026)~\cite{brainiac} & SSL foundation model, ViT-B &
48{,}965 multi-sequence MRIs; reported downstream age task & 7.51 \\
Weerasekera et al.\ (2026)~\cite{weerasekera2026} & 3-D CNN &
Healthy controls, $n=155$; independent evaluation & 3.05 \\
Usman et al.\ (2026)~\cite{usman2026} & M-AVAE, sMRI-only analysis &
OpenBHB; 10-fold cross-validation & 3.15 \\
Rehman et al.\ (2026)~\cite{rehman2026} & SA-AVAE, sMRI-only analysis &
OpenBHB, $n=3{,}200$; 10-fold cross-validation & 2.906 \\
\midrule
\rowcolor[HTML]{EFEFEF}\textbf{This work} &
\textbf{Proposed framework (morphometric MLP and SimCLR-RN18)} &
\textbf{OpenBHB held-out set, $n=757$} &
\textbf{2.816} \\
\bottomrule
\end{tabularx}
\end{table}

\clearpage

\begin{figure}[h!]
\centering
\includegraphics[width=\linewidth]{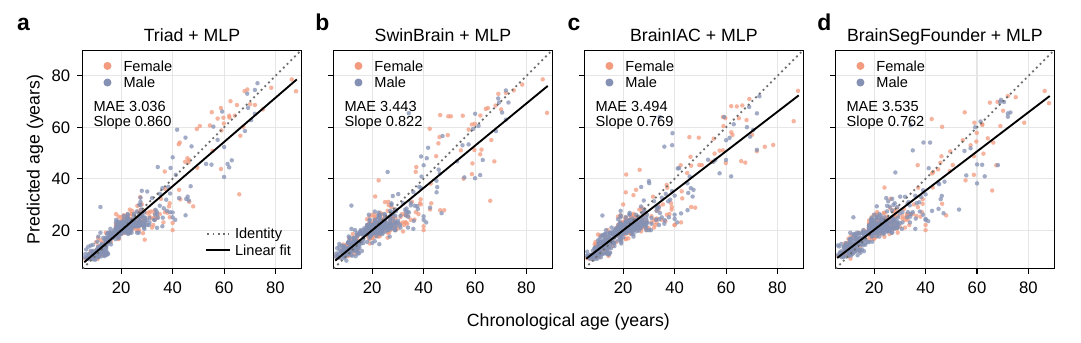}
\caption{Predicted versus chronological age for the four other foundation models
combined with the MLP. \textbf{a}, Triad. \textbf{b}, SwinBrain. \textbf{c},
BrainIAC. \textbf{d}, BrainSegFounder. Each point is one held-out participant
($N=757$), coloured by sex. The dotted line is the identity and the solid line
is the least-squares fit of predicted on chronological age, whose slope is
given with the MAE in each panel. The corresponding plot for SimCLR-RN18 is
shown in Fig.~4d of the main text.}
\label{fig:s1}
\end{figure}

\end{document}